\PassOptionsToPackage{fleqn}{amsmath}
\documentclass[a4paper,fleqn,numbers]{cas-dc}
\usepackage[numbers,sort&compress]{natbib}
\usepackage{enumitem}
\usepackage{bbm}
\usepackage{orcidlink}

\def\tsc#1{\csdef{#1}{\textsc{\lowercase{#1}}\xspace}}
\tsc{WGM}
\tsc{QE}
\tsc{EP}
\tsc{PMS}
\tsc{BEC}
\tsc{DE}
\begin{document}

\let\WriteBookmarks\relax
\def\floatpagepagefraction{1}
\def\textpagefraction{.001}
\shorttitle{SARA: Spatially-Aware Relation Alignment with Dynamic Scope Control for Medical RAG}
\shortauthors{Wu et~al.}

\title [mode = title]{SARA: Spatially-Aware Relation Alignment with Dynamic Scope Control for Retrieval-Augmented Medical Vision-Language Models}

\author[1]{Hong Wu}[orcid=0009-0006-9218-9999]
\ead{1120210224@mail.nankai.edu.cn}
\credit{Conceptualization, Methodology, Software,
Investigation, Visualization, Writing -- original draft}

\author[2]{Yajing Wu}[orcid=0000-0003-4735-0377]
\cormark[1]
\ead{yajing.wu@ia.ac.cn}
\credit{Conceptualization, Methodology, Supervision,
Writing -- review \& editing}

\author[2]{Yongqiang Tang}[orcid=0000-0001-9333-8200]
\cormark[1]
\ead{yongqiang.tang@ia.ac.cn}
\credit{Conceptualization, Methodology, Supervision,
Writing -- review \& editing}

\author[1,2,3]{Wensheng Zhang}[orcid=0000-0003-0752-941X]
\ead{zhangwenshengia@hotmail.com}
\credit{Supervision, Resources,
Writing -- review \& editing}

\affiliation[1]{
    organization={College of Computer Science, Nankai University},
    city={Tianjin},
    postcode={300350},
    country={China}
}
\affiliation[2]{
    organization={Institute of Automation, Chinese Academy of Sciences},
    city={Beijing},
    postcode={100190},
    country={China}
}
\affiliation[3]{
    organization={Guangzhou University},
    city={Guangzhou},
    postcode={510006},
    country={China}}

\cortext[cor1]{Corresponding author.}

% % \cortext[cor2]{Principal corresponding author}
% \fntext[fn1]{This is the first author footnote, but is common to third
%   author as well.}
% \fntext[fn2]{Another author footnote, this is a very long footnote and
%   it should be a really long footnote. But this footnote is not yet
%   sufficiently long enough to make two lines of footnote text.}

% \nonumnote{This note has no numbers. In this work we demonstrate $a_b$
%   the formation Y\_1 of a new type of polariton on the interface
%   between a cuprous oxide slab and a polystyrene micro-sphere placed
%   on the slab.
%   }

\begin{abstract}
\textbf{Retrieval-Augmented Generation (RAG) provides medical vision-language models (Med-VLMs) with external clinical evidence to reduce factual errors. However, retrievers in existing medical RAG approaches may be insufficiently sensitive to differences in the locations of similar pathological findings and their spatial relationships with surrounding anatomical structures. Moreover, fixed retrieval depths may exclude useful reports or retain distracting ones, while adaptive alternatives may incur additional supervised annotation costs or require preset truncation thresholds. To address these challenges, we propose SARA, a \textbf{S}patially-\textbf{A}ware \textbf{R}elation \textbf{A}lignment framework with dynamic scope control for retrieval-augmented Med-VLMs. Specifically, for medical evidence retrieval and matching, SARA aligns within-modality feature associations with targets induced by cross-modal correspondences, incorporating a position-guided spatial prior into the visual target to preserve local spatial associations. SARA further introduces an unsupervised scope control mechanism that determines the query-adaptive retrieval depth by detecting the largest adjacent gap in the ranked evidence similarity distribution, which does not require annotation. Extensive experiments on three benchmark datasets spanning radiology and ophthalmology demonstrate that the proposed SARA achieves more favorable performance across medical VQA and report generation.}
\end{abstract}


\maketitle

\section{Introduction}
Medical Vision-Language Models (Med-VLMs) have shown strong promise in medical visual question answering and report generation \citep{hartsock2024vision, chen2024chexagent, li2025context}, where reliable and verifiable outputs are essential for supporting clinical decision-making. However, Med-VLMs may still generate factually incorrect responses, as their parametric knowledge is often insufficient to support the clinical evidence required at inference time \citep{pal2023med}.  Retrieval-Augmented Generation (RAG) complements this parametric knowledge with clinically relevant reports retrieved from external medical repositories, providing auxiliary evidence to improve factuality \citep{lewis2020retrieval, xia2024rule, sun2025fact}.

% \wu{Research on retrieval-augmented Med-VLMs addresses evidence retrieval, context selection, and evidence integration. For evidence retrieval, early systems such as RAMM and MedDr rank references using image–text or image–image similarity, while FactMM-RAG mines training pairs using entity and relation overlap between reports (Yuan et al., 2023; He et al., 2024; Sun et al., 2025). For context selection, RULE calibrates retrieval depth using labeled validation data, whereas MMed-RAG and Kim et al. truncate ranked candidates using score-ratio and score-gap thresholds, respectively (Xia et al., 2024, 2025; Kim et al., 2026). For evidence integration, RULE uses preference tuning to mitigate retrieval-induced errors, and MMed-RAG additionally discourages responses that ignore the input image (Xia et al., 2024, 2025). MR-RAG regulates reference influence through relevance-guided attention (Li et al., 2026). However, report-level factual supervision does not explicitly align relations among image patches with those among report tokens, while the above context-selection methods require labeled calibration data or preset thresholds.}

Research on retrieval-augmented Med-VLMs has made advances in two aspects: (1) medical evidence retrieval and matching, and (2) retrieved evidence selection and utilization~\citep{liu2025improving}. The former focuses on retrieving clinically relevant evidence from external resources to improve its alignment with input medical images. The latter emphasizes the appropriate selection of retrieved evidence for effective use during generation.
% utilization in model predictions.
Regarding medical evidence retrieval and matching, RAMM~\citep{yuan2023ramm} strengthens multimodal representations by integrating retrieved image--text cases into visual representations through retrieval attention. To incorporate clinical facts into matching, FactMM-RAG~\citep{sun2025fact} improves clinical evidence matching by training a retriever on report pairs that share clinical facts identified through RadGraph. Beyond case reports, HeteroRAG~\citep{chen2026heterorag} supports heterogeneous evidence retrieval using modality-specific CLIP models for reports and corpus-specific query generation for medical documents. Regarding retrieved evidence selection and utilization, RULE~\citep{xia2024rule} calibrates retrieval depth through factuality-risk estimation. MMed-RAG~\citep{xia2025mmedrag} optimizes evidence selection through domain-aware retrieval and adaptive context selection. Rethinking RAG~\citep{kim2026rethinking} improves evidence utilization through gated cross-attention, reducing over-reliance on retrieved text during generation.

\begin{figure}
    \centering
    \includegraphics[width=\columnwidth]{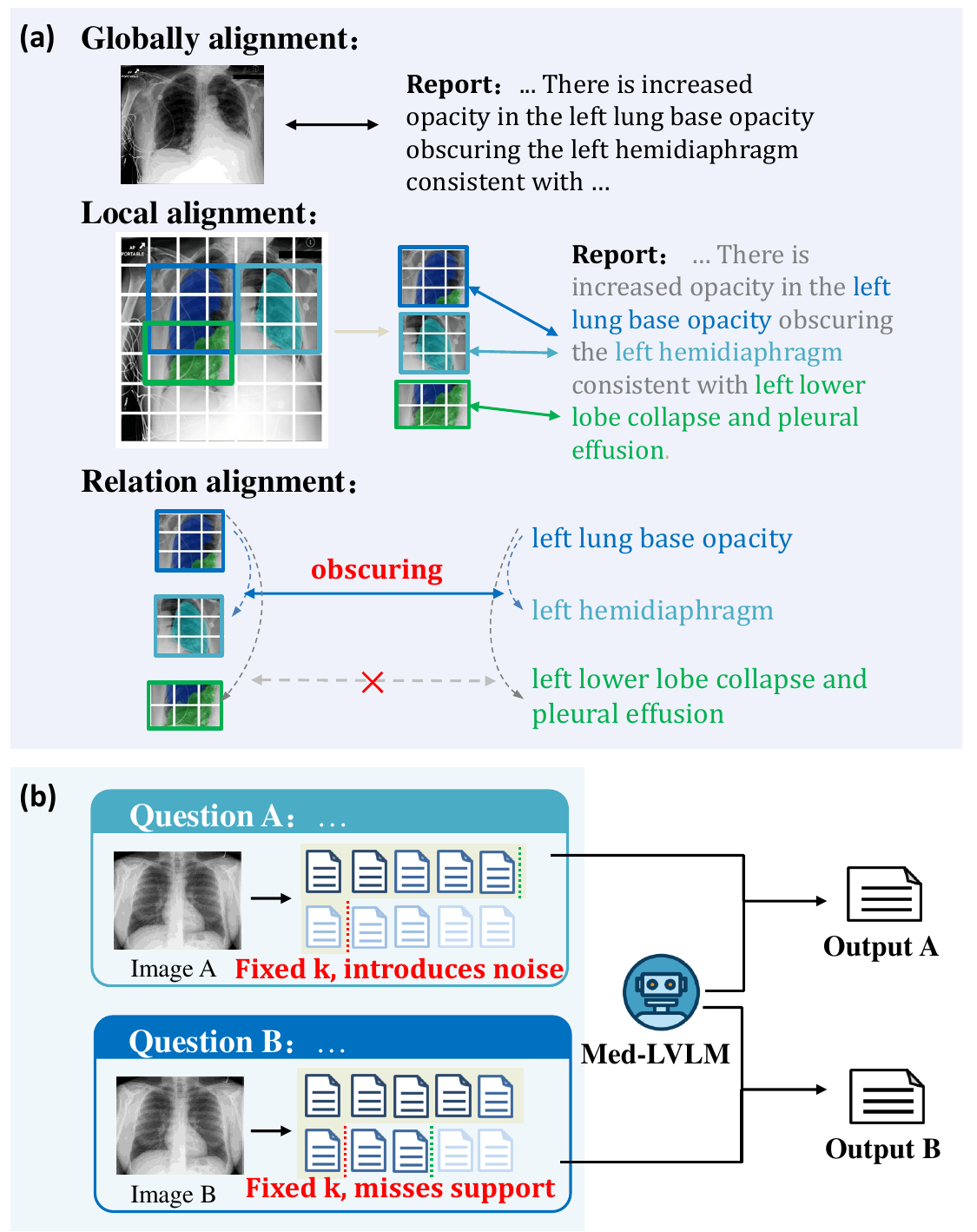}
    \caption{Two bottlenecks in medical RAG. (a) For retrieval relevance, global and local image--text matching captures individual clinical findings but does not explicitly establish their spatial relationships. (b) For retrieval scope, a fixed top-$k$ either introduces noise or misses needed evidence.}
    \label{fig:motivation}
\end{figure}

Despite these advances, challenges remain in retrieval-augmented Med-VLMs. \textit{First}, at the retrieval stage, representations need to distinguish reports with similar findings but different anatomical relationships. Fig.~\ref{fig:motivation}(a) illustrates this requirement: global image--report similarity and local matches for ``left lung base opacity'' and ``left hemidiaphragm'' alone do not establish whether the ``obscuring'' relation described in the report is supported by the spatial relationship between the corresponding image regions. Existing studies model relations among local image--text matches~\citep{li2025reclf}, supervise entity locations~\citep{wu2023medklip}, or use report graphs to construct factual training pairs~\citep{sun2025fact}. However, these objectives do not explicitly constrain consistency between within-modality feature associations and those implied by cross-modal correspondences. Strong image–report matching alone does not ensure that the learned representations preserve the local associations needed to distinguish reports with similar findings but different anatomical contexts.
\textit{Second}, improved retrieval ranking does not by itself determine how many reports should enter the generation context. As illustrated in Fig.~\ref{fig:motivation}(b), a fixed retrieval depth may retain weakly relevant reports for some images while excluding useful references for others~\citep{asai2024self, jiang2023active}. RULE~\citep{xia2024rule} calibrates retrieval depth using factuality-risk estimates from labeled data, whereas MMed-RAG~\citep{xia2025mmedrag} truncates a top-$k$ list when the log-ratio of adjacent similarity scores exceeds a preset threshold. Both approaches regulate reference scope, but retain additional requirements for labeled calibration or threshold specification.

% \wu{This motivates position-guided relation regularization during dual-encoder training to better preserve local relational information in the representations used for report ranking.}

To address these challenges, we propose SARA, a \textbf{S}patially-\textbf{A}ware \textbf{R}elation \textbf{A}lignment framework for retrieval-augmented Med-VLMs. Specifically, SARA regularizes a dual-encoder retriever by aligning within-modality feature associations with targets induced by cross-modal correspondences. The visual target incorporates a position-guided spatial prior that favors nearby patches, encouraging the learned retrieval representations to preserve local spatial associations. For retrieval scope control, 
SARA applies a largest-gap criterion to the ranked image--report similarity scores. Reports preceding this gap are retained, adapting the reference scope to each image without labeled calibration data or a preset truncation threshold. Extensive experiments on three benchmarks spanning radiology and ophthalmology demonstrate that SARA achieves more favorable performance on most evaluated metrics for medical VQA and report generation.
Our main contributions are as follows:
\begin{itemize}[leftmargin=1.5em, labelsep=0.5em]
\itemsep=0pt
\item We propose spatially aware relation regularization for a dual-encoder retriever in retrieval-augmented Med-VLMs, aligning within-modality feature associations with cross-modally induced targets and incorporating a position-guided spatial prior into the visual target.
\item We introduce dynamic scope control into SARA, using the largest adjacent gap in ranked similarity scores to determine the number of reference reports for each image, without labeled calibration data or a preset truncation threshold.
\item Extensive experiments on three benchmark datasets spanning radiology and ophthalmology demonstrate that SARA achieves more favorable performance on most evaluated metrics for medical VQA and report generation. 
\end{itemize}

The remainder of this paper is organized as follows. Section~\ref{sec:related_work} reviews related work on medical retrieval-augmented generation, multimodal retrieval, and adaptive retrieval strategies. Section~\ref{sec:method} introduces the proposed SARA framework, focusing on spatial relation alignment and dynamic retrieval scope control. Section~\ref{sec:experiments} presents experimental results and analyses to evaluate the effectiveness of SARA. Finally, Section~\ref{sec:conclusion} concludes the paper.

\section{Related Work}
\label{sec:related_work}
In this section, we first review retrieval augmentation in Med-VLMs to situate SARA within existing frameworks. We then examine multimodal retrieval models and adaptive retrieval strategies, focusing on evidence matching and reference selection.

\subsection{Retrieval Augmentation in Medical Vision-Language Models}
Representative open-source Med-VLMs, including Med-Flamingo, MedVInT, RadFM, and LLaVA-Med~\citep{moor2023med, zhang2024pmcvqa, wu2025towards, li2023llava}, have established strong foundations for medical multimodal understanding and generation. Despite their strong performance on medical VQA and report generation, factual inconsistency remains a persistent concern due to the inherent limitations of parametric knowledge~\citep{zhang2024biomedclip, chen2024chexagent}. Existing studies have explored various approaches to improving factuality. One line modifies the decoding process without introducing external evidence, including DoLa~\citep{chuang2024dola}, OPERA~\citep{huang2024opera}, and VCD~\citep{leng2024mitigating}. The other line, RAG, supplements the generator with externally grounded information~\citep{lewis2020retrieval}.
Early medical RAG research focused on improving generation with external clinical knowledge, including retrieval-enhanced multimodal representations of image--report cases~\citep{yuan2023ramm} and systematic evaluations of biomedical knowledge sources and retrievers~\citep{xiong2024benchmarking}.
Subsequent studies emphasized evidence reliability by calibrating retrieval and refining preference-based learning~\citep{xia2024rule}, improving clinical evidence matching through fact-aware retriever training~\citep{sun2025fact}, and adapting retrieval and context selection to medical domains~\citep{xia2025mmedrag}. Further research has explored deeper evidence utilization through structured knowledge-guided clinical reasoning~\citep{zhao2025medrag} and gated integration of retrieved evidence into visual representations~\citep{kim2026rethinking}.

\begin{figure*}
	\centering
	\includegraphics[width=\textwidth]{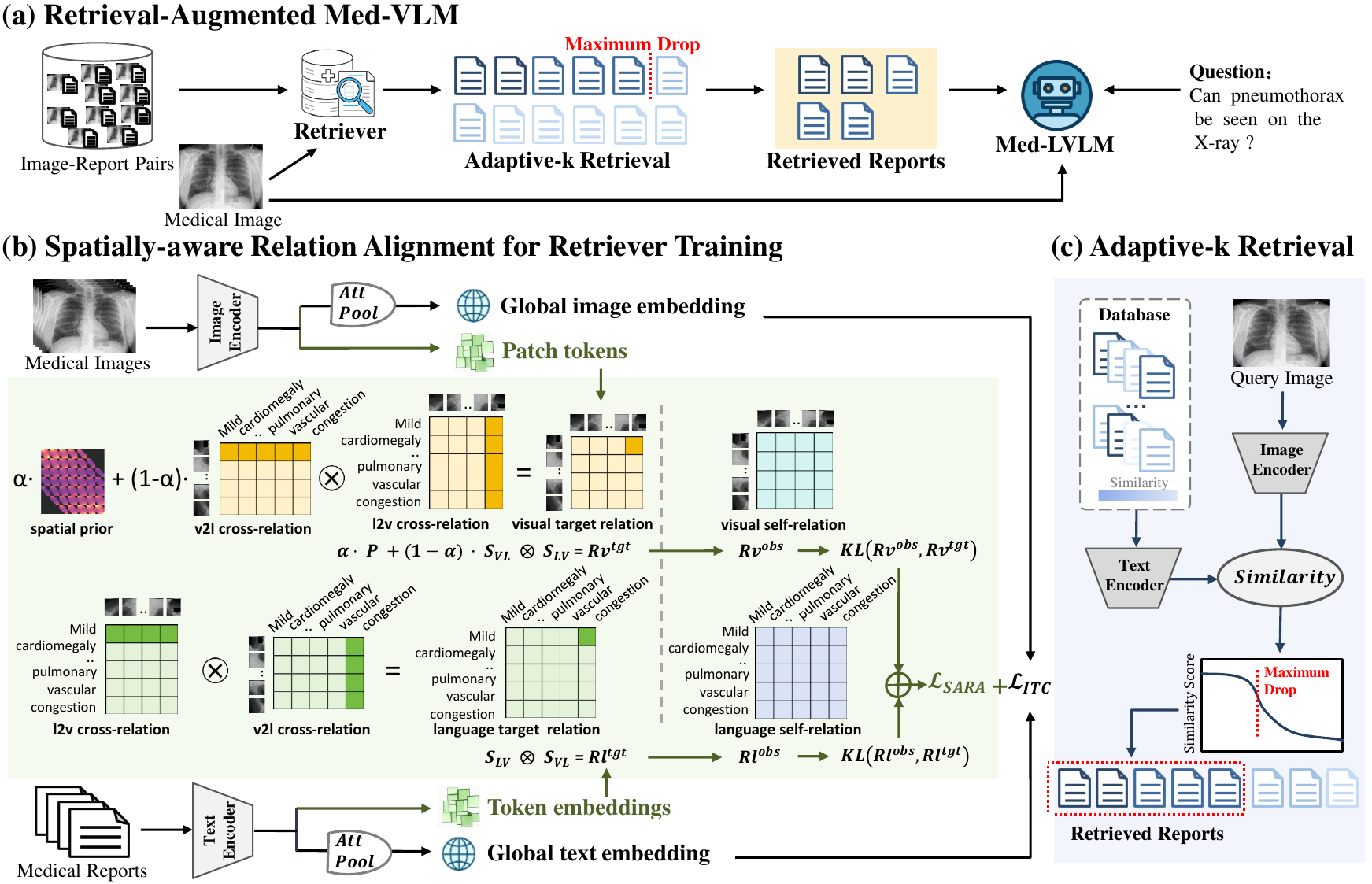}
    \caption{Overview of the proposed SARA framework.
    (a) Retrieval-augmented Med-VLM inference using the input image, task-specific text query, and selected reference reports.
    (b) Dual-encoder retriever training with spatial relation alignment, which aligns within-modality feature associations with targets induced by cross-modal correspondences and incorporates a position-guided spatial prior into the visual target.
    (c) Dynamic retrieval scope control, which retains the top-ranked reports preceding the largest adjacent gap in image--report similarity scores.
    }
	\label{fig:method}
\end{figure*}

\subsection{Medical Multimodal Retrieval Models}
The retriever plays a critical role in RAG systems, as the quality of retrieved evidence directly affects downstream generation. Dual-encoder architectures~\citep{radford2021learning} are widely adopted for their efficiency and scalability in large-scale retrieval. ConVIRT~\citep{zhang2022contrastive} learns visual representations through bidirectional contrastive learning on paired medical images and reports, while MedCLIP~\citep{wang2022medclip} extends contrastive learning to unpaired data and mitigates false negatives through medical semantic matching. These methods primarily focus on global image--text alignment, whereas fine-grained matching calls for more detailed alignment~\citep{suo2024knowledge}.
% These methods primarily focus on global image--text alignment. To capture finer-grained correspondences, 
GLoRIA~\citep{huang2021gloria} learns global and local representations by aligning image regions with report words, while FILIP~\citep{yao2021filip} introduces token-wise late interaction for fine-grained image--text alignment. PubMedCLIP and BioMedCLIP~\citep{eslami2023pubmedclip, zhang2024biomedclip} further demonstrate the benefits of domain-specific representation learning for biomedical image--text retrieval.

Recent studies have further explored relational and spatial information. RECLF~\citep{li2025reclf} constructs a graph of local image--text matches and uses attention-based reasoning to model their semantic relationships, while weighting matches according to their clinical importance. MedKLIP~\citep{wu2023medklip} uses knowledge-enhanced entity descriptions to align medical entities with image regions for spatial localization. Beyond the medical domain, ADGIN~\citep{li2026adgin} uses dynamic graph structures and bidirectional cross-modal interactions to model associations among visual regions and semantic relationships between image regions and textual tokens. However, modeling relations among local matches, establishing entity-level correspondences, or enabling graph-based cross-modal interactions does not necessarily ensure explicit alignment between visual and textual feature associations.
% However, modeling relations among local matches or establishing entity-level correspondences does not necessarily capture how visual and textual feature associations support each other across modalities.

\subsection{Adaptive Retrieval in Medical Multimodal RAG}
The amount of retrieved evidence directly affects the balance between information sufficiency and contextual noise. Conventional RAG systems typically adopt a fixed top-$k$ retrieval strategy~\citep{jiang2023active, jeong2024adaptive, xia2024rule, xia2025mmedrag}, which overlooks the varying evidence requirements of different queries. To address this limitation, recent studies have explored adaptive retrieval mechanisms. Self-RAG~\citep{asai2024self} uses self-reflection to determine when retrieval is needed, while Active RAG~\citep{jiang2023active} dynamically retrieves information during generation. Adaptive-RAG~\citep{jeong2024adaptive} selects among no retrieval, single-step retrieval, and iterative retrieval according to question complexity.
ACRA~\citep{zhang2025acra} regulates retrieval depth through depth-aware adaptive beam search, progressively increasing the matching threshold with search depth.
Adaptive-$k$~\citep{taguchi2025adaptive}, proposed for long-context text question answering, uses similarity-based context selection to adapt retrieval depth to query-specific evidence requirements.
% A complementary depth rule is Adaptive-$k$~\citep{taguchi2025adaptive}, proposed for long-context text question answering, which identifies the largest adjacent gap in ranked similarity scores to determine retrieval depth.
In medical RAG, RULE~\citep{xia2024rule} calibrates retrieval depth using factuality-risk estimates derived from labeled validation data, while MMed-RAG~\citep{xia2025mmedrag} adaptively truncates retrieved reports based on a preset threshold applied to the log-ratio of adjacent similarity scores. 
Nevertheless, adaptive retrieval scope control without labeled calibration or preset truncation thresholds remains less explored in medical image--report retrieval.
% Nevertheless, adaptive retrieval scope control in medical image--report retrieval remains less explored.

\section{Method}
\label{sec:method}
As illustrated in Fig.~\ref{fig:method}(a), SARA retrieves and selects reference reports for an input image and provides them, together with the image and task-specific text query, to a Med-VLM. During retriever training (Fig.~\ref{fig:method}(b)), SARA regularizes within-modality feature associations in the dual-encoder retriever through spatial relation alignment. At inference, the trained dual-encoder retriever ranks candidate reports from the external database according to their similarity to the input image. Dynamic retrieval scope control (Fig.~\ref{fig:method}(c)) then retains the top-ranked reports preceding the largest adjacent gap in similarity scores.

\subsection{Spatial Relation Alignment for Medical Multimodal Retrieval}
\label{sec:spatial_relation_alignment}
SARA constructs target relation distributions by composing bidirectional cross-modal correspondences and incorporates a position-guided spatial prior into the visual target. The observed within-modality relations are then aligned with these targets.

\subsubsection{Image--Text Relation Modeling}
Since dual-encoder retrievers encode images and texts independently, they lack joint attention maps. We therefore construct within-modality self-relation matrices and bidirectional cross-modal relation matrices.
Let $\mathbf{V}=[\mathbf{v}_1,\dots,\mathbf{v}_{M}]^\top\in\mathbb{R}^{M\times d}$ and $\mathbf{L}=[\mathbf{l}_1,\dots,\mathbf{l}_{N}]^\top\in\mathbb{R}^{N\times d}$ denote the $M$ visual patch features and $N$ textual token features in the shared embedding space, respectively. After row-wise $\ell_2$ normalization of $\mathbf{V}$ and $\mathbf{L}$, we define the within-modality self-relation matrices for visual patches and textual tokens as
\begin{equation}
\mathbf{S}_{\mathcal{VV}}=\mathbf{V}\mathbf{V}^\top,\qquad
\mathbf{S}_{\mathcal{LL}}=\mathbf{L}\mathbf{L}^\top.
\label{eq:self_relation_matrix}
\end{equation}
Their entries quantify within-modality feature associations through pairwise cosine similarity.

The bidirectional cross-modal relation matrices are defined as
\begin{equation}
\mathbf{S}_{\mathcal{VL}}=g(\mathbf{V}\mathbf{L}^{\top}),\qquad
\mathbf{S}_{\mathcal{LV}}=g(\mathbf{L}\mathbf{V}^{\top}),
\label{eq:cross_attention_matrix}
\end{equation}
where $g(\cdot)$ denotes a row-wise normalization function that converts each row into a probability distribution. The rows of $\mathbf{S}_{\mathcal{VL}}$ and $\mathbf{S}_{\mathcal{LV}}$ represent patch-to-token and token-to-patch relation distributions, respectively.

\subsubsection{Position-Guided Spatial Prior Construction}
Nearby visual patches often share local anatomical structures in medical images \citep{wang2022multi}. Motivated by this spatial locality, we construct a position-guided spatial prior that favors nearby patches during spatial relation alignment. 
For the $M=HW$ visual patches arranged on an $H\times W$ grid, let $\mathbf{c}_i$ denote the two-dimensional grid coordinate of patch $i$, where $i\in\{1,\dots,M\}$. The normalized grid distance between patch $i$ and patch $j$ is defined as
\begin{equation}
d_{ij}=\frac{\|\mathbf{c}_i-\mathbf{c}_j\|_2}{\sqrt{(H-1)^2+(W-1)^2}},
\label{eq:distance}
\end{equation}
where the denominator normalizes the distance by the maximum possible distance on the grid.

\begin{figure}
	\centering
	\includegraphics[width=.9\columnwidth]{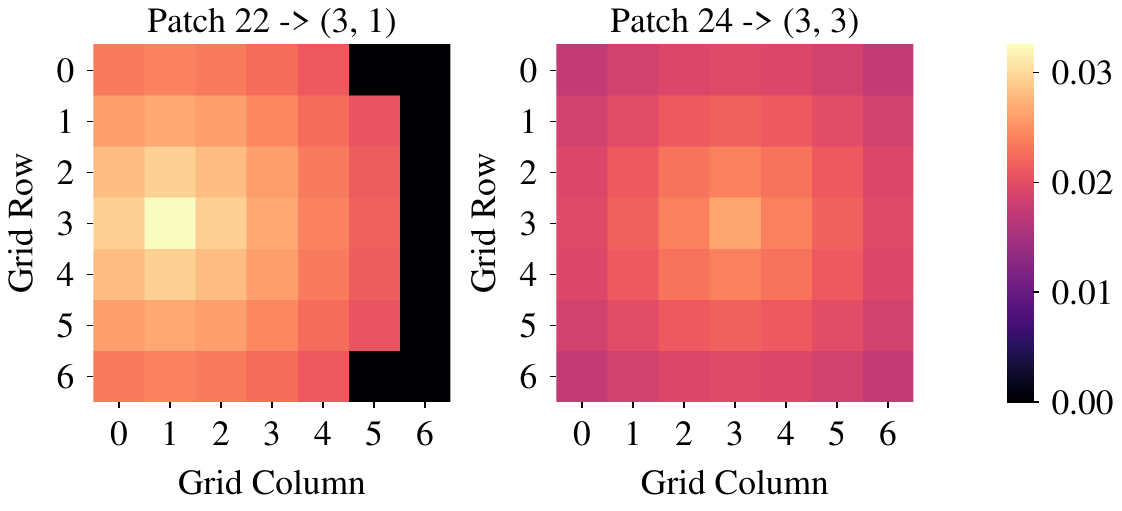}
	\caption{Position-guided spatial prior for two example patches. Warmer colors denote larger prior weights; black denotes exact zeros outside the
    truncated neighborhood.}
	\label{fig:spatial_prior_patches}
\end{figure}

Based on this distance, the position-guided spatial prior is defined as
\begin{equation}
P_{ij}=\frac{\exp(-d_{ij})\,\mathbbm{I}(d_{ij}\le T)}
{\sum_{k=1}^{M}\exp(-d_{ik})\,\mathbbm{I}(d_{ik}\le T)},
\label{eq:p_sp_ij}
\end{equation}
where $T\geq0$ is the truncation threshold and $\mathbbm{I}(\cdot)$ denotes the indicator function. The prior assigns larger weights to nearby patches and zero weight beyond $T$, with each row summing to one.
As illustrated in Fig.~\ref{fig:spatial_prior_patches}, for each reference patch (e.g., patch~22 at a near-boundary location and patch~24 at the grid center), Eq.~\eqref{eq:p_sp_ij} computes a prior distribution centered on that patch over all other patches on the grid. This prior is later injected into the visual relation target in Eq.~\eqref{eq:target_relation}.

\subsubsection{Relation Alignment Objective}
Since $\mathbf{S}_{\mathcal{VV}}$ and $\mathbf{S}_{\mathcal{LL}}$ index visual patches and textual tokens, respectively, they cannot be directly compared entrywise. Instead, we construct dimension-matched target relation distributions for each modality by composing the bidirectional cross-modal relation matrices:
\begin{equation}
\begin{aligned}
\tilde{R}_{v}
&=\operatorname{Normalize}(\mathbf{S}_{\mathcal{VL}}\mathbf{S}_{\mathcal{LV}}),\\
\tilde{R}_{l}
&=\operatorname{Normalize}(\mathbf{S}_{\mathcal{LV}}\mathbf{S}_{\mathcal{VL}}),
\end{aligned}
\label{eq:cross_induced_relation}
\end{equation}
where $\tilde{R}_{v}$ and $\tilde{R}_{l}$ are the visual and textual target relation distributions, respectively, and $\operatorname{Normalize}(\cdot)$ normalizes each row into a probability distribution. The visual product maps visual patches to textual tokens and back to visual patches, while the textual product applies the reverse composition.

The position-guided spatial prior $P$ is defined on the visual patch grid and is incorporated only into the visual target:
\begin{equation}
\begin{aligned}
R^{tgt}_{v}&=(1-\alpha)\tilde{R}_{v}+\alpha P,\\
R^{tgt}_{l}&=\tilde{R}_{l},
\end{aligned}
\label{eq:target_relation}
\end{equation}
where $\alpha\in[0,1]$ controls the contribution of the spatial prior.

SARA obtains the observed relation distributions by applying row-wise softmax to the visual and textual self-relation matrices:
\begin{equation}
\begin{aligned}
R^{obs}_{v}&=\operatorname{softmax}(\mathbf{S}_{\mathcal{VV}}),\\
R^{obs}_{l}&=\operatorname{softmax}(\mathbf{S}_{\mathcal{LL}}),
\end{aligned}
\label{eq:observed_relation}
\end{equation}
where $R^{obs}_{v}$ and $R^{obs}_{l}$ denote the observed visual and textual relation distributions, respectively. We align the observed relation distributions with their corresponding target relation distributions using a symmetric KL regularizer~\citep{ren2021learning}:
\begin{equation}
\begin{aligned}
\mathcal{L}_{\mathrm{SARA}}
=&\ \operatorname{m\mbox{-}KL}(R^{obs}_{v},R^{tgt}_{v})\\
&+\operatorname{m\mbox{-}KL}(R^{obs}_{l},R^{tgt}_{l}),
\end{aligned}
\label{eq:sara_loss}
\end{equation}
where $\operatorname{m\mbox{-}KL}$ denotes the row-wise mean symmetric Kullback-Leibler divergence. This regularizer encourages within-modality feature associations to agree with the target relation distributions, with spatial guidance on the visual side.

Finally, the retriever is trained with the standard image--text contrastive loss and the proposed SARA regularizer:
\begin{equation}
\mathcal{L}=\mathcal{L}_{\mathrm{ITC}}+\lambda\,\mathcal{L}_{\mathrm{SARA}},
\label{eq:final_loss}
\end{equation}
where $\mathcal{L}_{\mathrm{ITC}}$ denotes the standard image--text contrastive loss and $\lambda$ controls the strength of the SARA regularizer.

\subsection{Dynamic Retrieval Scope Control}
\label{sec:dynamic_retrieval_scope_control}
A fixed retrieval depth retains the same number of reference reports for every input image, potentially excluding useful reports in some cases while retaining weakly relevant ones in others. To address this limitation, SARA uses dynamic retrieval scope control to determine the number of reference reports from the ranked image--report similarity scores.

At inference, the trained dual-encoder retriever (Section~\ref{sec:spatial_relation_alignment}) encodes the input image as a global representation $\mathbf{v}$ and each of the $C$ candidate reports in the external database as $\mathbf{l}_p$. The image--report similarity score is computed as
\begin{equation}
s_p = \tau \cdot \mathbf{v}^{\top}\mathbf{l}_p,
\quad p \in \{1,\dots,C\},
\label{eq:image_report_score}
\end{equation}
where $\tau>0$ is a learned temperature scalar. We sort these scores in descending order to obtain $s'_1\ge\cdots\ge s'_C$, where $s'_p$ denotes the $p$-th largest score.

A pronounced drop between adjacent scores indicates that extending the reference set would include a report with substantially lower image--report similarity. SARA uses this score separation to define a heuristic retrieval boundary at the largest adjacent score gap. Specifically, the adjacent score gaps are computed as
\begin{equation}
\Delta_q = s'_q - s'_{q+1},
\quad q=1,\ldots,C-1.
\end{equation}
The retrieval boundary is determined by
\begin{equation}
k = \underset{q\in\{1,\ldots,C-1\}}{\arg\max}\,\Delta_q,
\end{equation}
where $C\ge2$ and $k$ denotes the number of retained reference reports. After sorting, SARA computes all $C-1$ adjacent score gaps in a single pass and retains the reports corresponding to $s'_1,\ldots,s'_k$ as the reference set for Med-VLM generation. The selected retrieval scope therefore depends on the position of the largest score drop for each input image, without labeled calibration data, a preset truncation threshold, or additional learnable parameters.
% Fig.~\ref{fig:spatial_prior_patches} shows the prior distributions for reference patches near the grid boundary and at the grid center. This prior is incorporated into the visual target in Eq.~\eqref{eq:target_relation}.

\section{Experiments}
\label{sec:experiments}
In this section, we evaluate the performance of the proposed SARA framework on medical visual question answering and report generation across three benchmarks. We present comparisons with representative baselines, ablation studies, and hyperparameter sensitivity analysis.

\subsection{Experimental Setup}
\subsubsection{Datasets}
We evaluate SARA on medical visual question answering and report generation using three public datasets: IU-Xray~\citep{demner2016preparing}, MIMIC-CXR~\citep{johnson2019mimic}, and Harvard-FairVLMed~\citep{luo2024fairclip}. IU-Xray and MIMIC-CXR are widely used chest X-ray benchmarks in radiology, while Harvard-FairVLMed extends the evaluation to ophthalmology. Following prior studies~\citep{xia2024rule,xia2025mmedrag},
we adopt the original training, validation, and test splits,
as summarized in Table~\ref{tab:dataset_statistics}.
We train and validate the retriever on the corresponding splits
and construct the retrieval database exclusively from training reports.
Both tasks are evaluated on the same test set, where each record
contains a VQA question, its ground-truth answer, and a reference report.
Multiple records may correspond to the same image.

\subsubsection{Baselines}
We compare SARA with two categories of baselines using LLaVA-Med-1.5 (7B)~\citep{li2023llava} as the common generator backbone. First, we include standard decoding strategies (greedy decoding and beam search) and hallucination mitigation methods (DoLa \citep{chuang2024dola}, OPERA~\citep{huang2024opera}, and VCD~\citep{leng2024mitigating}), all without external retrieval. Second, retrieval-augmented baselines include the retrieval strategy of MedDr~\citep{he2026generalizable}, FactMM-RAG~\citep{sun2025fact}, RULE~\citep{xia2024rule}, and MMed-RAG~\citep{xia2025mmedrag}. For a separate model-level comparison, we include representative standalone open-source Med-VLMs: Med-Flamingo~\citep{moor2023med}, MedVInT~\citep{zhang2024pmcvqa}, RadFM~\citep{wu2025towards}, and LLaVA-Med-1.5 without retrieval.

\subsubsection{Evaluation Metrics}
Following previous studies~\citep{sun2025fact, xia2025mmedrag}, we evaluate closed-ended medical VQA using accuracy (Acc), F1 score, and area under the receiver operating characteristic curve (AUC). Acc measures the proportion of correct answers, F1 is the harmonic mean of precision and recall, and AUC measures discrimination across decision thresholds. 
For report generation, we evaluate generated reports against reference reports using BLEU~\citep{papineni2002bleu}, ROUGE-L~\citep{lin2004rouge}, and METEOR~\citep{banerjee2005meteor}. BLEU combines modified $n$-gram precision with a brevity penalty, ROUGE-L measures overlap based on the longest common subsequence, and METEOR uses unigram alignment with stemming and synonym matching. To assess the effectiveness of adaptive-$k$ retrieval, we compute Relative Error Reduction (RER) following the error evaluation in RULE~\citep{xia2024rule}, where task error is defined as $1 - Acc$ for VQA. RER measures the percentage reduction in this error achieved by adaptive-$k$ retrieval compared to the best fixed-$k$ baseline.

\begin{table}[width=0.95\linewidth,cols=5,pos=t]
\centering
\caption{Dataset statistics. Training and validation counts refer to image–report pairs, while evaluation counts represent test records and unique images.}
\label{tab:dataset_statistics}
\begin{tabular}{lcccc}
\toprule
& \multicolumn{2}{c}{Retriever} &
\multicolumn{2}{c}{Evaluation} \\
\cmidrule(lr){2-3}\cmidrule(lr){4-5}
Dataset & Train & Val & \ Records & \ Images \\
\midrule
IU-Xray & 1,034 & 1,035 & 2,573 & 589 \\
MIMIC-CXR & 3,000 & 1,000 & 3,470 & 700 \\
Harvard-FairVLMed & 7,000 & 1,000 & 4,285 & 713 \\
\bottomrule
\end{tabular}
\end{table}

\begin{table}[width=0.95\linewidth,cols=2,pos=t]
\centering
\caption{Prompt templates for medical VQA and report generation.}
\label{tab:prompt_templates}
\footnotesize
\setlength{\tabcolsep}{4pt}
\renewcommand{\arraystretch}{1.1}
\begin{tabular}{p{0.10\linewidth}p{0.76\linewidth}}
\toprule
Task & Prompt Template \\
\midrule
VQA &
You are provided with a medical image, an image-related
question and \{topk\} reference summaries: \{reference\}

\par\smallskip
Please answer the question based on the image and the
reference summaries and choose from the following two
options: [yes, no].

\par\smallskip
It should be noted that the diagnostic information in the
reference summaries cannot be directly used as the basis
for diagnosis, but should only be used for reference and
comparison.

\par\smallskip
Question: \{question\}

\par\smallskip
\textless image\textgreater
\\
\midrule
RG &
You are provided with a medical image, an image-related
question and \{topk\} reference summaries: \{reference\}

\par\smallskip
Please generate a clinical summary based on the image
and the reference summaries.

\par\smallskip
It should be noted that the diagnostic information in the
reference summaries cannot be directly used as the basis
for diagnosis, but should only be used for reference and
comparison.

\par\smallskip
Question: Please describe this medical image.

\par\smallskip
\textless image\textgreater
\\
\bottomrule
\end{tabular}
\end{table}

\subsubsection{Implementation Details}

In contrast to RULE~\citep{xia2024rule}, which relies on a medical ClinicalBERT as its text encoder, we initialize our retriever from an OpenCLIP checkpoint pretrained on CC12M, with a ResNet-50 vision encoder and a general Transformer text encoder. Global embeddings are $\ell_2$-normalized and ranked by cosine similarity. 
% Global embeddings are $\ell_2$-normalized, and image--report scores follow Eq.~\eqref{eq:image_report_score}, which ranks equivalently to cosine similarity.
To preserve fine-grained anatomical correspondence, local visual and textual features are mapped into the shared CLIP space via the existing attention-pooling and text projections, without additional heads. We set the shared embedding dimension to $d=1024$ to match the native embedding width of the RN50-CC12M checkpoint, updating all dual-encoder parameters during training and optimizing the retriever with $\lambda=0.1$, $\alpha=0.75$, and $T=0.5$. Training runs for 360 epochs using AdamW with a learning rate of 5e-5, weight decay 0.05, batch size 32, and a 50-step linear warmup followed by cosine decay. For each dataset a retriever is trained independently with random seed 0, and we adopt the final-epoch checkpoint as the trained retriever. All experiments run on four NVIDIA A40 GPUs (48~GB each) with PyTorch~2.1.2, OpenCLIP~2.23.0, and Transformers~4.37.2.

At inference, following RULE~\citep{xia2024rule} and MMed-RAG~\citep{xia2025mmedrag}, we use the publicly released LLaVA-Med-1.5 (7B)~\citep{li2023llava} as the common generator backbone. For each dataset, candidate reports are drawn from its training set, and at most 30 are retrieved without truncating report text. VQA uses sampling with temperature 0.2; report generation uses 15-beam search. Prompt templates are given in Table~\ref{tab:prompt_templates}.

\begin{table*}[width=1.9\linewidth,cols=10,pos=t]
\centering
\caption{Comparison with baselines on medical VQA. The best results are highlighted in bold.}
\label{tab:vqa_main}
\resizebox{.92\textwidth}{!}{
\begin{tabular}{lccccccccc}
\toprule
Method
  & \multicolumn{3}{l}{IU-Xray}
  & \multicolumn{3}{l}{MIMIC-CXR}
  & \multicolumn{3}{l}{Harvard-FairVLMed} \\
\cmidrule(lr){2-4}\cmidrule(lr){5-7}\cmidrule(lr){8-10}
  & Acc & F1 & AUC
  & Acc & F1 & AUC
  & Acc & F1 & AUC \\
\midrule
LLaVA-Med-1.5
  & 75.47 & 64.04 & 67.46
  & 75.79 & 80.49 & 68.84
  & 63.03 & 74.11 & 63.05 \\
\midrule
+ Greedy
  & 76.88 & 65.59 & 68.74
  & 78.32 & 86.75 & 71.13
  & 82.54 & 85.98 & 70.09 \\
+ Beam Search
  & 76.91 & 66.06 & 68.77
  & 81.56 & 86.36 & 73.79
  & 80.93 & 88.08 & 68.94 \\
+ DoLa
  & 78.00 & 66.75 & 72.19
  & 81.35 & 85.73 & 72.73
  & 76.87 & 85.53 & 67.10 \\
+ OPERA
  & 70.59 & 61.54 & 63.22
  & 69.34 & 76.66 & 62.46
  & 71.41 & 81.37 & 65.59 \\
+ VCD
  & 68.99 & 54.35 & 61.08
  & 70.89 & 75.57 & 64.61
  & 65.88 & 77.20 & 64.16 \\
\midrule
+ MedDr
  & 83.33 & 67.80 & 77.15
  & 55.16 & 56.18 & 58.47
  & 70.17 & 80.72 & 64.15 \\
+ FactMM-RAG
  & 84.51 & 68.51 & 77.07
  & 77.58 & 81.86 & 70.09
  & 83.67 & 87.21 & 72.20 \\
+ RULE
  & 87.84 & 78.00 & 85.78
  & 83.92 & 87.49 & 83.44
  & 87.12 & 92.89 & 77.08 \\
+ MMed-RAG
  & \textbf{89.54} & 80.72 & 87.13
  & 83.57 & 88.49 & 85.08
  & 87.94 & 92.78 & 80.81 \\
\midrule
\textbf{SARA (Ours)}
  & 88.72 & \textbf{81.75} & \textbf{90.54}
  & \textbf{90.84} & \textbf{92.35} & \textbf{91.12}
  & \textbf{93.52} & \textbf{96.24} & \textbf{86.37} \\
\bottomrule
\end{tabular}
}
\end{table*}

\begin{table*}[width=1.9\linewidth,cols=10,pos=t]
\centering
\caption{Comparison with baselines on medical report generation. The best results are highlighted in bold.}
\label{tab:rg_main}
\resizebox{.92\textwidth}{!}{
\begin{tabular}{lccccccccc}
\toprule
Method
  & \multicolumn{3}{l}{IU-Xray}
  & \multicolumn{3}{l}{MIMIC-CXR}
  & \multicolumn{3}{l}{Harvard-FairVLMed} \\
\cmidrule(lr){2-4}\cmidrule(lr){5-7}\cmidrule(lr){8-10}
  & BLEU & ROUGE-L & METEOR
  & BLEU & ROUGE-L & METEOR
  & BLEU & ROUGE-L & METEOR \\
\midrule
LLaVA-Med-1.5
  & 9.64 & 12.26 & 8.21
  & 12.11 & 13.05 & 11.16
  & 18.11 & 11.36 & 10.75 \\
\midrule
+ Greedy
  & 11.47 & 15.38 & 12.69
  & 16.63 & 14.26 & 14.19
  & 17.98 & 11.49 & 13.77 \\
+ Beam Search
  & 12.10 & 16.21 & 13.17
  & 16.97 & 14.74 & 14.43
  & 18.37 & 12.62 & 14.50 \\
+ DoLa
  & 11.79 & 15.82 & 12.72
  & 17.11 & 14.89 & 14.81
  & 18.26 & 12.51 & 14.51 \\
+ OPERA
  & 10.66 & 14.70 & 12.01
  & 15.40 & 12.52 & 13.72
  & 16.59 & 11.47 & 13.63 \\
+ VCD
  & 10.42 & 14.14 & 11.59
  & 15.18 & 12.30 & 13.38
  & 16.73 & 11.38 & 13.89 \\
\midrule
+ MedDr
  & 12.37 & 16.45 & 13.50
  & 18.59 & 15.72 & 16.77
  & 19.82 & 13.72 & 15.40 \\
+ FactMM-RAG
  & 14.70 & 18.05 & 15.92
  & 18.71 & 15.84 & 16.82
  & 20.82 & 14.17 & 15.31 \\
+ RULE
  & 27.53 & 23.16 & 27.99
  & 18.61 & 15.96 & 17.42
  & 22.35 & 14.93 & 17.74 \\
+ MMed-RAG
  & 31.38 & 25.59 & 32.43
  & 23.25 & 12.34 & 20.47
  & \textbf{24.82} & 16.59 & 19.85 \\
\midrule
\textbf{SARA (Ours)}
  & \textbf{34.85} & \textbf{29.28} & \textbf{33.78}
  & \textbf{31.92} & \textbf{19.34} & \textbf{24.18}
  & 24.36 & \textbf{17.13} & \textbf{21.84} \\
\bottomrule
\end{tabular}
}
\end{table*}

\subsection{Experimental Results}
\label{sec:experimental_results}
\subsubsection{Medical VQA and Report Generation Results}

Tables~\ref{tab:vqa_main} and~\ref{tab:rg_main} show that SARA achieves the best results in 16 of the 18 dataset-metric comparisons against decoding-time and retrieval-augmented baselines using the same LLaVA-Med-1.5 backbone.

For medical VQA, SARA leads on all three metrics on MIMIC-CXR and Harvard-FairVLMed, improving accuracy over the strongest baseline on each dataset by 6.92 and 5.58 percentage points, respectively. On IU-Xray VQA, SARA trails MMed-RAG in accuracy by 0.82 percentage points but improves F1 and AUC by 1.03 and 3.41 points.
This indicates stronger score discrimination without a corresponding advantage in overall answer accuracy.
For report generation, SARA leads on all three metrics on IU-Xray and MIMIC-CXR, with BLEU gains of 3.47 and 8.67 points over MMed-RAG, respectively. On Harvard-FairVLMed, SARA scores 0.46 points lower than MMed-RAG in BLEU but improves ROUGE-L by 0.54 points and METEOR by 1.99 points. Higher scores under subsequence and flexible unigram matching need not yield higher BLEU, which combines n-gram precision with a brevity penalty.

\begin{table}[width=0.95\linewidth,cols=4,pos=t]
\centering
\caption{Comparison with representative open-source Med-VLMs on VQA accuracy (\%).}
\label{tab:open_source}
\begin{tabular}{lccc}
\toprule
Model & IU-Xray & MIMIC-CXR & FairVLMed \\
\midrule
Med-Flamingo & 26.74 & 61.27 & 42.06 \\
MedVInT & 73.34 & 66.06 & 35.92 \\
RadFM & 26.67 & 69.30 & 52.47 \\
LLaVA-Med-1.5 & 75.47 & 75.79 & 63.03 \\
\midrule
\textbf{SARA (Ours)} & \textbf{88.72} & \textbf{90.84} & \textbf{93.52} \\
\bottomrule
\end{tabular}
\end{table}

\begin{table}[t]
\centering
\scriptsize
\setlength{\tabcolsep}{5.8pt}
\caption{Ablation study of SARA components.
R, SRA, and DSC denote retrieval, spatial relation alignment,
and dynamic retrieval scope control.
Fixed retrieval uses $k=15$.}
\label{tab:ablation}
\begin{tabular}{lccc}
\toprule
Model & IU-Xray & MIMIC-CXR & FairVLMed \\
\midrule
LLaVA-Med-1.5 & 75.47 & 75.79 & 63.03 \\
+ R & 76.70 & 82.20 & 86.14 \\
+ R + SRA & 83.03 & 89.76 & 91.38 \\
+ R + DSC & 77.89 & 84.80 & 87.33 \\
\midrule
\textbf{+ R + SRA + DSC (Ours)}
& \textbf{88.72} & \textbf{90.84} & \textbf{93.52} \\
\bottomrule
\end{tabular}
\end{table}

% \begin{table}[t]
% \centering
% \scriptsize
% \setlength{\tabcolsep}{4pt}
% \caption{Ablation study of SARA components. G, R, S, and A denote global alignment, relation alignment, spatial prior, and adaptive-\(k\), respectively.}
% \label{tab:ablation}
% \begin{tabular}{lccccccc}
% \toprule
% Model & G & R & S & A & IU-Xray & MIMIC-CXR & FairVLMed \\
% \midrule
% OpenCLIP & \checkmark & \xmark & \xmark & \xmark & 75.47 & 75.79 & 63.03 \\
% OpenCLIP & \checkmark & \xmark & \xmark & \checkmark & 77.89 & 84.80 & 87.33 \\
% OpenCLIP & \checkmark & \checkmark & \xmark & \checkmark & 83.08 & 89.71 & 91.24 \\
% \midrule
% \textbf{SARA (Ours)} & \checkmark & \checkmark & \checkmark & \checkmark
%   & \textbf{88.72} & \textbf{90.84} & \textbf{93.52} \\
% \bottomrule
% \end{tabular}
% \end{table}

\begin{figure}
	\centering
	\includegraphics[width=.85\columnwidth]{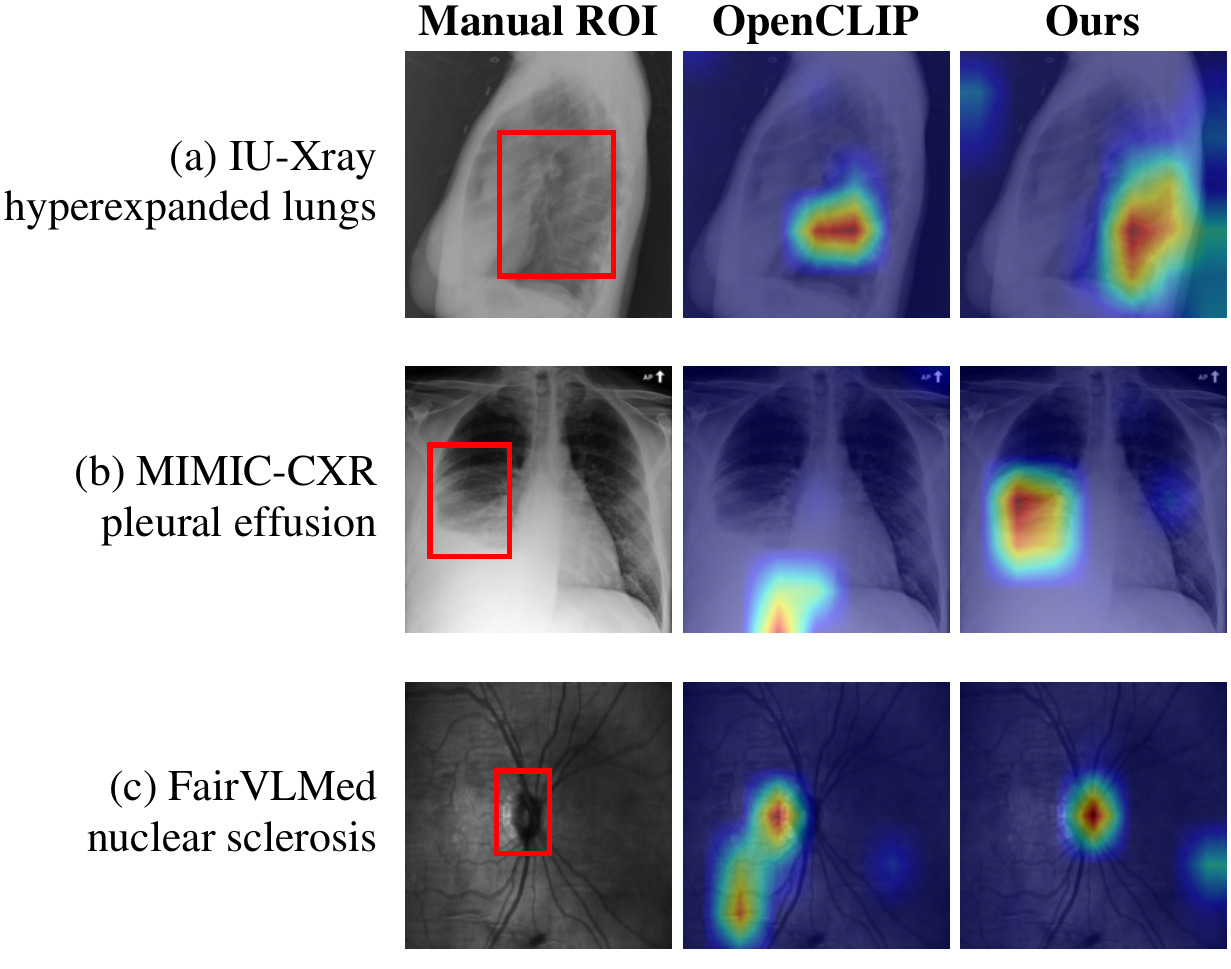}
	\caption{Activation maps for image--text matching before and after SARA fine-tuning. Red boxes indicate regions manually marked for visualization purposes.}
	\label{fig:visualizations}
\end{figure}

\begin{table*}[width=1.9\linewidth,cols=8,pos=t]
\centering
\caption{Effects of spatial relation alignment and retrieval depth on medical VQA and report generation. R, SRA, and DSC denote retrieval, spatial relation alignment, and dynamic retrieval scope control, respectively. Fixed retrieval uses $k=5$, $10$, or $15$ as specified.}
\label{tab:retrieval_strategy}
\resizebox{.92\textwidth}{!}{
\begin{tabular}{llcccccc}
\toprule
\multirow{2}{*}{Model}
& \multirow{2}{*}{Retrieval Depth}
& \multicolumn{2}{c}{IU-Xray}
& \multicolumn{2}{c}{MIMIC-CXR}
& \multicolumn{2}{c}{FairVLMed} \\
\cmidrule(lr){3-4} \cmidrule(lr){5-6} \cmidrule(lr){7-8}
& & VQA & RG & VQA & RG & VQA & RG \\
\midrule
LLaVA-Med-1.5
  & -- & 75.47 & 9.64 & 75.79 & 12.11 & 63.03 & 18.11 \\
\midrule
\multirow{3}{*}{+ R}
  & Fixed $k=5$  & 76.76 & 19.16 & 82.25 & 17.23 & 85.81 & 17.56 \\
  & Fixed $k=10$ & 77.16 & 19.06 & 81.01 & 16.61 & 85.93 & 18.63 \\
  & Fixed $k=15$ & 76.70 & 18.77 & 82.20 & 14.53 & 86.14 & 17.68 \\
\midrule
+ R + DSC
  & Adaptive-$k$ & 77.89 & 24.75 & 84.80 & 21.81 & 87.33 & 20.03 \\
\midrule
\multirow{3}{*}{+ R + SRA}
  & Fixed $k=5$  & 81.21 & 30.43 & 89.48 & 23.71 & 91.22 & 21.59 \\
  & Fixed $k=10$ & 83.20 & 30.47 & 89.76 & 24.17 & 91.22 & 21.09 \\
  & Fixed $k=15$ & 83.03 & 29.50 & 89.76 & 24.22 & 91.38 & 20.31 \\
\midrule
\textbf{+ R + SRA + DSC (Ours)}
  & \textit{Adaptive-$k$}
  & \textbf{88.72} & \textbf{34.85}
  & \textbf{90.84} & \textbf{31.92}
  & \textbf{93.52} & \textbf{24.36} \\
\bottomrule
\end{tabular}
}
\end{table*}

% \begin{table*}[width=1.9\linewidth,cols=8,pos=t]
% \centering
% \caption{Isolated effects of relation alignment and retrieval depth on VQA and report generation.}
% \label{tab:retrieval_strategy}
% \resizebox{.93\textwidth}{!}{
% \begin{tabular}{llcccccc}
% \toprule
% \multirow{2}{*}{Model} & \multirow{2}{*}{Retrieval Strategy}
% & \multicolumn{2}{l}{IU-Xray}
% & \multicolumn{2}{l}{MIMIC-CXR}
% & \multicolumn{2}{l}{FairVLMed} \\
% \cmidrule(lr){3-4} \cmidrule(lr){5-6} \cmidrule(lr){7-8}
% & & VQA & RG & VQA & RG & VQA & RG \\
% \midrule
% \multirow{1}{*}{LLaVA-Med-1.5}
%   & -- & 75.47 & 9.64 & 75.79 & 12.11 & 63.03 & 18.11 \\
% \midrule
% \multirow{4}{*}{LLaVA-Med-1.5}
%   & Fixed retrieval 5 & 76.76 & 19.16 & 82.25 & 17.23 & 85.81 & 17.56 \\
%   & Fixed retrieval 10 & 77.16 & 19.06 & 81.01 & 16.61 & 85.93 & 18.63 \\
%   & Fixed retrieval 15 & 76.70 & 18.77 & 82.20 & 14.53 & 86.14 & 17.68 \\
%   & Adaptive-$k$ & 77.89 & 24.75 & 84.80 & 21.81 & 87.33 & 20.03 \\
% \midrule
% \multirow{4}{*}{Spatially-Aware Relational Alignment}
%   & Fixed retrieval 5 & 81.21 & 30.43 & 89.48 & 23.71 & 91.22 & 21.59 \\
%   & Fixed retrieval 10 & 83.20 & 30.47 & 89.76 & 24.17 & 91.22 & 21.09 \\
%   & Fixed retrieval 15 & 83.03 & 29.50 & 89.76 & 24.22 & 91.38 & 20.31 \\
%   & \textit{Adaptive}-$k$ (\textbf{SARA})
%     & \textbf{88.72} & \textbf{34.85} & \textbf{90.84}
%     & \textbf{31.92} & \textbf{93.52} & \textbf{24.36} \\
% \bottomrule
% \end{tabular}
% }
% \end{table*}

\subsubsection{Comparison with Standalone Med-VLMs}
While Tables~\ref{tab:vqa_main} and~\ref{tab:rg_main} compare decoding-time and retrieval-augmented methods using the same LLaVA-Med-1.5 backbone, Table~\ref{tab:open_source} compares SARA with standalone open-source Med-VLMs, including Med-Flamingo \citep{moor2023med}, MedVInT \citep{zhang2024pmcvqa}, RadFM \citep{wu2025towards}, and LLaVA-Med-1.5 \citep{li2023llava}. SARA achieves the highest VQA accuracy across all three datasets, outperforming its underlying LLaVA-Med-1.5 backbone by 13.25, 15.05, and 30.49 percentage points on IU-Xray, MIMIC-CXR, and Harvard-FairVLMed, respectively. 
These results demonstrate that SARA achieves higher VQA accuracy than the evaluated standalone Med-VLMs across radiology and ophthalmology while retaining the LLaVA-Med-1.5 backbone.

\subsection{Ablation Study}
\label{sec:model_analysis}
We conduct ablation studies on the two proposed modules, spatial relation alignment (SRA) and dynamic retrieval scope control (DSC). Table~\ref{tab:ablation} summarizes the VQA results under different component configurations. With fixed retrieval, incorporating SRA improves accuracy by 6.33, 7.56, and 5.24 percentage points on IU-Xray, MIMIC-CXR, and Harvard-FairVLMed, respectively, demonstrating the effectiveness of constraining within-modality feature associations using cross-modal correspondences. DSC improves accuracy by 1.19, 2.60, and 1.19 percentage points on the three datasets, compared with fixed retrieval. Combining SRA with DSC yields further accuracy gains of 10.83, 6.04, and 6.19 percentage points over DSC alone. The complete SARA model achieves the highest accuracy on all three datasets, demonstrating the effectiveness of combining spatial relation alignment with dynamic retrieval scope control.

% \wu{We conduct ablation studies on the two proposed modules, spatial relation alignment and dynamic retrieval scope control. Table~\ref{tab:ablation} summarizes the component configurations and their VQA results. Accuracy increases as components are progressively introduced, with the complete SARA model achieving the highest accuracy on all three datasets. Compared with the $G$-only baseline, the $G+A$ configuration improves accuracy by 2.42, 9.01, and 24.30 percentage points on IU-Xray, MIMIC-CXR, and Harvard-FairVLMed, respectively.}
% \wu{With dynamic retrieval scope control enabled, adding relation alignment further improves accuracy by 5.19, 4.91, and 3.91 percentage points on the three datasets, respectively. These gains support using cross-modal correspondences to constrain within-modality feature associations beyond global image--text matching. Incorporating the position-guided spatial prior yields additional gains of 5.64, 1.13, and 2.28 percentage points, indicating that positional information provides useful guidance beyond cross-modally induced relation targets alone. The consistent improvements across datasets support combining relation alignment with the position-guided spatial prior.}

The following subsections examine the two modules separately through controlled comparisons and further analyses to understand their effectiveness.

\subsubsection{Effectiveness of Spatial Relation Alignment}
Table~\ref{tab:retrieval_strategy} shows that spatial relation alignment improves VQA accuracy and report-generation BLEU across all three datasets at fixed retrieval depths ($k=5$, $10$, and $15$) and under adaptive retrieval. These gains persist with the number of retained reports held constant, supporting the usefulness of the learned retrieval representations.

The distinction lies in the supervision applied to local features. Global image--text alignment optimizes the compatibility of entire image--report pairs but does not explicitly constrain within-modality feature associations through the paired modality. Spatial relation alignment introduces these constraints through cross-modal correspondences, while the position-guided spatial prior favors associations between neighboring patches. Together, they make local relational structure and image geometry explicit parts of retriever training. Such supervision can help distinguish candidate reports that describe similar findings in different anatomical contexts, even though inference still uses global image--report similarity.

Fig.~\ref{fig:visualizations} provides qualitative evidence consistent with this interpretation. In the IU-Xray example, SARA's activations align more closely with the manually marked region than OpenCLIP's localized responses. In the MIMIC-CXR and Harvard-FairVLMed examples, SARA produces more localized responses around the marked regions, whereas OpenCLIP exhibits activations near the lower image boundary or more dispersed responses. These changes illustrate how the learned representations become more spatially focused in the displayed cases, while the fixed-depth comparisons establish their benefit for downstream generation.

\subsubsection{Effectiveness of Dynamic Retrieval Scope Control}

\begin{figure}
	\centering
	\includegraphics[width=.95\columnwidth]{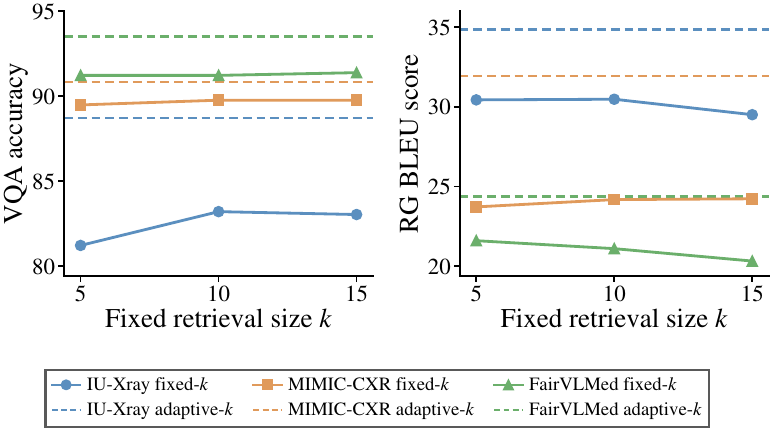}
	\caption{Fixed-\(k\) sensitivity analysis across datasets and tasks.
    Solid lines denote fixed retrieval depths with \(k\in\{5,10,15\}\), while dashed lines denote adaptive-$k$ results.}
	\label{fig:adaptive_k_sensitivity}
\end{figure}

To isolate the contribution of dynamic retrieval scope control, Table~\ref{tab:retrieval_strategy} compares dynamic selection with fixed depths $k\in\{5,10,15\}$ while keeping each retriever unchanged. Dynamic retrieval scope control outperforms all tested fixed depths in VQA accuracy and BLEU across the three datasets, both with and without spatial relation alignment.

Fig.~\ref{fig:adaptive_k_sensitivity} further examines the effect of fixed retrieval depth using the retriever trained with spatial relation alignment. On Harvard-FairVLMed, increasing $k$ from 5 to 15 raises VQA accuracy from 91.22 to 91.38 but reduces BLEU from 21.59 to 20.31. This contrast shows that retaining more reports does not consistently improve performance, and the best tested fixed depth can differ between tasks on the same dataset. Dynamic retrieval scope control allows the reference count to vary with each image's similarity-score distribution, providing flexibility beyond a uniform retrieval depth.

\begin{figure}
	\centering
	\includegraphics[width=.65\columnwidth]{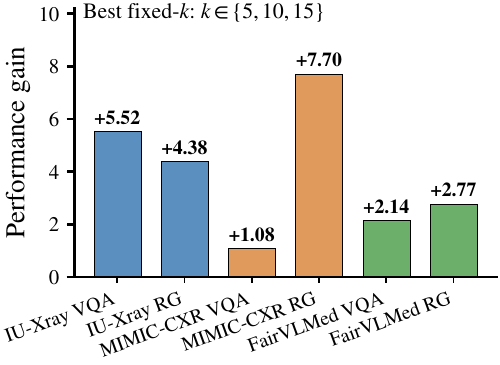}
	\caption{Adaptive-$k$ gain over the best fixed-\(k\) strategy.
    The best fixed \(k\) is chosen per dataset and task from \(k\in\{5,10,15\}\).}
	\label{fig:adaptive_k_gain}
\end{figure}

For the same retriever, Fig.~\ref{fig:adaptive_k_gain} compares dynamic retrieval scope control with the best fixed depth for each dataset and task within $k\in\{5,10,15\}$. VQA accuracy improves by 1.08-5.52 percentage points, while BLEU increases by 2.77-7.70 points. 
The corresponding VQA error reductions are 32.86\%, 10.55\%, and 24.83\% on IU-Xray, MIMIC-CXR, and Harvard-FairVLMed, respectively, as reported in Table~\ref{tab:error_reduction}. 
These gains demonstrate the effectiveness of dynamic retrieval scope control even against the best tested fixed-depth alternatives.

\begin{table}[t]
\centering
\caption{Relative error reduction (RER) of adaptive-$k$ retrieval on medical VQA, relative to the best fixed $k\in\{5,10,15\}$.}
% \caption{Relative error reduction of adaptive-\(k\) retrieval.}
\label{tab:error_reduction}
\begin{tabular}{lccc}
\toprule
Metric & IU-Xray & MIMIC-CXR & FairVLMed \\
\midrule
RER (\%) & 32.86 & 10.55 & 24.83 \\
\bottomrule
\end{tabular}
\end{table}

\begin{figure}
	\centering
	\includegraphics[width=.99\columnwidth]{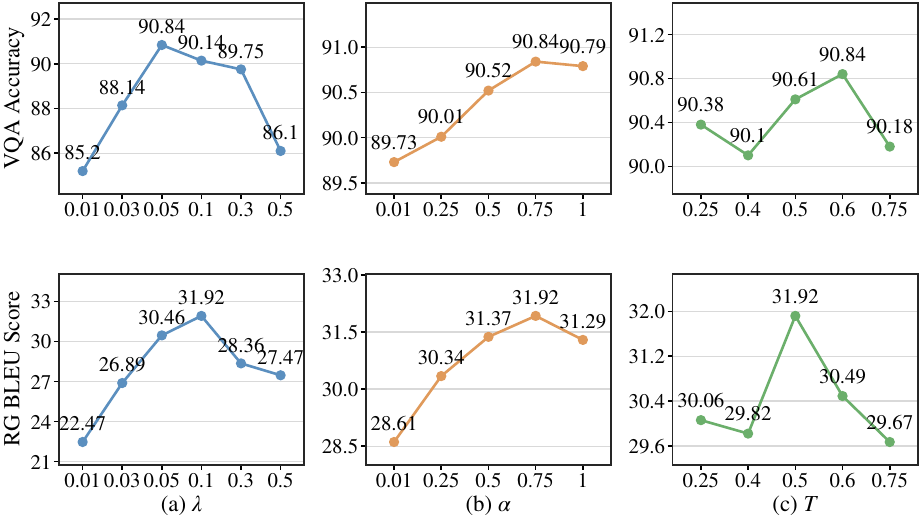}
	\caption{Hyperparameter sensitivity of SARA on VQA accuracy (top)
    and RG BLEU (bottom).
    (a)~Effect of the SARA regularizer weight~$\lambda$.
    (b)~Effect of the spatial-prior mixing coefficient~$\alpha$.
    (c)~Effect of the spatial neighborhood threshold~$T$.
    The default setting is $\lambda=0.1$, $\alpha=0.75$, and $T=0.5$.
    }
	\label{fig:hyperparameter_sensitivity}
\end{figure}

\subsection{Hyperparameter Sensitivity Analysis}
\label{sec:sensitivity_analysis}

We examine the sensitivity of SARA to the regularizer weight $\lambda$, the spatial-prior mixing coefficient $\alpha$, and the spatial neighborhood threshold $T$. Fig.~\ref{fig:hyperparameter_sensitivity} reports VQA accuracy and report-generation BLEU when each hyperparameter is varied while the others remain at their default values.

Fig.~\ref{fig:hyperparameter_sensitivity}(a) shows that moderate regularizer weights outperform the smallest and largest tested values. VQA accuracy peaks at $\lambda=0.05$, whereas BLEU reaches its maximum of 31.92 at $\lambda=0.1$. This pattern suggests that relation alignment benefits from an appropriate balance with the image--text contrastive objective: insufficient weighting limits its contribution, while excessive weighting may reduce the benefit of global matching supervision.

In Fig.~\ref{fig:hyperparameter_sensitivity}(b), both metrics improve as $\alpha$ increases to 0.75 and decline slightly at $\alpha=1$. At $\alpha=1$, the visual relation target contains only the spatial prior, removing the cross-modally induced component. The observed peak at $\alpha=0.75$ therefore favors combining spatial locality with cross-modal correspondences when constructing the visual target.

The effect of $T$ is nonmonotonic, as shown in Fig.~\ref{fig:hyperparameter_sensitivity}(c). BLEU peaks at $T=0.5$, while VQA accuracy peaks at $T=0.6$. Since $T$ determines the spatial extent of the prior, these differing optima suggest that the preferred neighborhood range depends on the downstream task.

\section{Conclusion}
\label{sec:conclusion}
In this work, we address two key challenges in retrieval-augmented Med-VLMs: insufficient sensitivity to spatial relationships among similar pathological findings and the difficulty of determining an appropriate retrieval scope without additional annotations or preset truncation thresholds. To address these challenges, we propose SARA, a Spatially-Aware Relation Alignment framework with dynamic retrieval scope control. SARA regularizes within-modality feature associations using cross-modal correspondences and incorporates a position-guided spatial prior into the visual target. It further determines the retrieval depth for each query by identifying the largest adjacent gap in the ranked similarity distribution. 
Extensive experiments on three benchmarks spanning radiology and ophthalmology show that SARA improves medical VQA accuracy and medical report generation quality relative to representative retrieval-augmented baselines.
% Extensive experiments on three benchmarks spanning radiology and ophthalmology demonstrate that SARA outperforms representative retrieval-augmented baselines, improving medical VQA accuracy and medical report generation quality.

% Despite its promising performance, the current spatial relation alignment relies on a fixed visual feature grid. Future work could incorporate anatomical structures to establish more clinically meaningful spatial constraints, or explore multi-scale features to better capture pathological findings at different spatial scales. Moreover, a smooth similarity score distribution can make the retrieval boundary difficult to identify. More robust boundary detection methods could improve the stability of adaptive retrieval while preserving its annotation-free nature.

\printcredits

%\bibliographystyle{cas-model2-names}
%\bibliography{cas-refs}

%\vskip3pt

% \bio{}
% Author biography without author photo.
% Author biography. Author biography. Author biography.
% Author biography. Author biography. Author biography.
% Author biography. Author biography. Author biography.
% Author biography. Author biography. Author biography.
% Author biography. Author biography. Author biography.
% Author biography. Author biography. Author biography.
% Author biography. Author biography. Author biography.
% Author biography. Author biography. Author biography.
% Author biography. Author biography. Author biography.
% \endbio

% \bio{figs/cas-pic1}
% Author biography with author photo.
% Author biography. Author biography. Author biography.
% Author biography. Author biography. Author biography.
% Author biography. Author biography. Author biography.
% Author biography. Author biography. Author biography.
% Author biography. Author biography. Author biography.
% Author biography. Author biography. Author biography.
% Author biography. Author biography. Author biography.
% Author biography. Author biography. Author biography.
% Author biography. Author biography. Author biography.
% \endbio

% \bio{figs/cas-pic1}
% Author biography with author photo.
% Author biography. Author biography. Author biography.
% Author biography. Author biography. Author biography.
% Author biography. Author biography. Author biography.
% Author biography. Author biography. Author biography.
% \endbio

\end{document}